\documentclass[letterpaper, 10 pt, conference]{ieeeconf} %

\IEEEoverridecommandlockouts %

\usepackage{amsmath} %
\usepackage{amssymb} %
\usepackage{siunitx} %
\usepackage[T1]{fontenc}
\usepackage[utf8]{inputenc}
\usepackage{todonotes}
\usepackage{befehle} %

\newcommand{\tk}{k} %
\usepackage{pstool}
\usepackage{xcolor}
\usepackage{import}
\usepackage{graphicx}
\usepackage{makecell}
\usepackage{subcaption}
\usepackage{multirow}
\usepackage{booktabs}
\usepackage{overpic}

\DeclareCaptionLabelSeparator{periodspace}{.\quad}
\usepackage[colorlinks=true,allcolors=blue]{hyperref}

\makeatletter
\def\@citex[#1]#2{%
  \let\@citea\@empty
  \@cite{\@for\@citeb:=#2\do
    {\@citea\def\@citea{], [}%
     \edef\@citeb{\expandafter\@firstofone\@citeb\@empty}%
     \if@filesw\immediate\write\@auxout{\string\citation{\@citeb}}\fi
     \@ifundefined{b@\@citeb}{\mbox{\reset@font\bfseries ?}%
       \G@refundefinedtrue
       \@latex@warning
         {Citation `\@citeb' on page \thepage \space undefined}}%
       {\hbox{\hyper@@link[cite]{}{ieeecite.\@citeb}%
          {\csname b@\@citeb\endcsname}}}}}{#1}}

\let\IEEEhyp@bibitem\@bibitem
\def\@bibitem#1{%
  \IEEEhyp@bibitem{#1}%
  \Hy@raisedlink{\hyper@anchorstart{ieeecite.#1}\hyper@anchorend}}
\let\IEEEhyp@lbibitem\@lbibitem
\def\@lbibitem[#1]#2{%
  \IEEEhyp@lbibitem[#1]{#2}%
  \Hy@raisedlink{\hyper@anchorstart{ieeecite.#2}\hyper@anchorend}}
\makeatother

\title{\LARGE \bf
Self-Stiffening Continuum Robots through Environmental Contact using Contact-Implicit Trajectory Optimization with Elastostatic Models
}

\author{Tim-David Job, Martin Bensch, Thomas Seel and Moritz Schappler
\thanks{All authors are with the Leibniz University Hannover, Institute of Mechatronic Systems. tim-david.job@imes.uni-hannover.de}%
}

\let\oldthebibliography\thebibliography
\renewcommand{\thebibliography}[1]{%
  \oldthebibliography{#1}%
  \setlength{\itemsep}{0pt}%
  \setlength{\parsep}{0pt}%
  \setlength{\topsep}{2pt}}

\makeatletter
\g@addto@macro\normalsize{%
  \setlength{\abovedisplayskip}{6pt plus 2pt minus 2pt}%
  \setlength{\belowdisplayskip}{6pt plus 2pt minus 2pt}%
  \setlength{\abovedisplayshortskip}{2pt plus 2pt}%
  \setlength{\belowdisplayshortskip}{3pt plus 2pt minus 2pt}%
}
\makeatother

\begin{document}

\maketitle
\thispagestyle{empty}
\pagestyle{empty}

\begin{abstract}

Continuum robots must be compliant enough not to damage their environment, yet stiff enough to apply process forces and to operate without excessive oscillation or deflection.
This conflict is usually resolved in hardware through additional stiffening mechanisms or larger cross-sections, which is not an option whenever the accessible workspace dictates a slender design.
This paper shows that the same robot can stiffen itself without any hardware modification, by actively exploiting contact with its environment.
A contact-implicit trajectory optimization problem is formulated to determine, over an entire motion, at which time steps the robot establishes which contacts and how strongly it loads them.
Neither the number nor the locations of the contacts are prescribed. Both follow from the solution of the optimization problem.
The robot is described by a first-order dynamics model with tendon forces as inputs and contact by complementarity conditions and regularized Coulomb friction. The resulting problem is solved with a staged Gauss--Newton scheme, and the stiffness of the resulting poses is evaluated with strictly enforced contact conditions.
For the static poses, the optimized tendon forces are then applied feedforward to a real six-segment robot driven by 18 tendons in a known environment.
\phantomsection\label{pos:1}The measured stiffness increases by up to a factor of 34 in the primary direction of support.
\end{abstract}


\section{INTRODUCTION}

Continuum robots (CRs)~\cite{russo2023continuum} face conflicting requirements: they must be as compliant as possible in order not to damage their environment, yet stiff enough for the defined interaction that many applications require.
A high length-to-diameter ratio aggravates this conflict, as such robots can no longer support themselves through their own structure.
It arises wherever slender robots operate in confined spaces, such as in endoscopy~\cite{burgnerkahrs2015continuum} or in-situ aeroengine inspection and repair~\cite{wang2021design}.

\begin{figure}[!t]
    \centering
    \def\svgwidth{\columnwidth}
    \graphicspath{{img/}}
    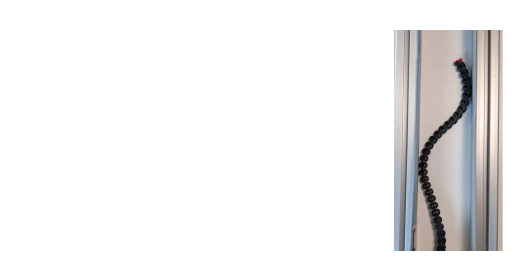
    \caption{A continuum robot that stiffens itself. The proposed method uses trajectory optimization
    to exploit contact with the environment.
    (a) Unstiffened reference and stiffened pose. Base configuration in blue, deflected configurations in red and green.
    For a static pose, the method finds an S-shape with two contact points.
    The deflection $\delta$ results from force $\vec{f}$.
    (b) The contacts are not prescribed: for the entire reference
    trajectory the optimization determines when the
    robot braces. (c) On the real
    robot, the measured stiffness of the braced configuration exceeds that of the
    unsupported reference by up to a factor of 34.}
    \label{fig:teaser}
\end{figure}

\phantomsection\label{pos:2}Stiffness determines the process forces that can be applied at the tip and the structure's susceptibility to oscillation, and thus the accuracy with which a task can be executed.
This is commonly addressed in hardware, either by additional intrinsic stiffening mechanisms such as inflatable elements~\cite{CHANG2025103018}, layer jamming~\cite{kim2013novel} or locally stiffened body segments~\cite{bruder2023increasing}, or by increasing the cross-section of the structure. An overview of these approaches is given in~\cite{fan2024overview}.
Both consume space where it is scarce and require a hardware redesign.
Stiffness can also be modulated through the actuation alone, as modeled for tendon-driven CRs in~\cite{oliverbutler2019continuum}.

It would therefore be desirable if such robots could stiffen themselves, using nothing but the environment that is already present (Fig.~\ref{fig:teaser}), and not only in a single pose:
for an entire trajectory, it should be planned autonomously when to establish which contacts, how strongly to load them, and when to detach again to continue the motion.
{}

\phantomsection\label{pos:3}Existing contact-aware planners for CRs avoid, tolerate, or exploit contact to reach a pose, but none optimizes the stiffness (Sec.~\ref{sec.related}).
We consider a \emph{pseudo continuum robot} (pseudo CR), a stack of rolling disks on an elastic backbone, described by a rigid-link model with elastic joints~\cite{job2023multiple}.
The task is treated as a trajectory optimization (TO) problem with an inverse-dynamics model and with the contact conditions as constraints, since the instants and locations of contact are subject to optimization.
Since the bodies that may come into contact cannot be narrowed down beforehand, every combination of robot body and environment geometry is treated as a potential contact whose force is optimized.
The stiffness objective and the loaded equilibrium states do not depend on the rigid-link model and are expected to carry over to continuum-mechanics models. The contact geometry is specific to the disk structure.

\subsection{Related Work}
\label{sec.related}

{}
Constant-curvature kinematics~\cite{webster2010design} and modal shape formulations~\cite{chirikjian1994modal} presuppose the curvature distribution and cannot represent the localized deformation imposed by a contact.
Cosserat rod models remove this restriction~\cite{rucker2011statics,till2019real}. The rigid-link model used here resolves each disk and thus represents contact at any point along the robot.

Table~\ref{tab:sota} groups contact-aware planning methods by how contact enters the problem and by their objective.

\subsubsection{Contact-implicit trajectory optimization}

{}
Mordatch et al.\ represent contact by continuous contact-activation variables over predefined contact patches~\cite{mordatch2012discovery,mordatch2012contact}.
{}
In~\cite{posa2014direct}, contact is modeled through complementarity-based rigid-body dynamics with Coulomb friction. Contact forces are optimized jointly with states and controls, without a prescribed contact-mode sequence.

\begin{table}[t]
  \centering
  \caption{Positioning of this work.}
  \label{tab:sota}
  \phantomsection\label{pos:4}%
  \footnotesize
  \setlength{\tabcolsep}{2pt}
  {}
  \resizebox{\columnwidth}{!}{\begin{tabular}{@{}lllllllcc@{}}
    \toprule
    Ref. & System & Model & Contact law & Selection & Problem & Solver
    & \makecell{Whole\\ traj.}
    & \makecell{Stiffn. in\\ obj.} \\
    \midrule
    \multicolumn{9}{@{}l}{\emph{Contact-implicit trajectory optimization}} \\
    \cite{mordatch2012discovery}    & Hum  & D & SC   & patch  & TO & QN   & \checkmark & -- \\
    \cite{mordatch2012contact}      & Hand & D & SC   & patch  & TO & QN   & \checkmark & -- \\
    \cite{posa2014direct}           & RB   & D & CC+F & pairs  & TO & SQP  & \checkmark & -- \\
    \cite{manchester2020variational}& RB   & D & CC+F & pairs  & TO & gen. & \checkmark & -- \\
    \cite{onol2019contact}          & RB   & D & SC   & pairs  & TO & SCvx & \checkmark & -- \\
    \cite{kurtz2025inverse}         & RB   & D & SC   & pairs  & TO & GN   & \checkmark & -- \\
    \addlinespace
    \multicolumn{9}{@{}l}{\emph{Contact in soft and continuum robots}} \\
    \cite{coevoet2017optimization}  & Soft & S & CC   & det.   & QP & QP   & --         & -- \\
    \cite{zhang2019motion}          & Soft & S & CC   & det.   & QP & QP   & --         & -- \\
    \cite{menager2025differentiable}& Soft & D & CC+F & det.   & NLP & gen. & --        & -- \\
    \cite{rao2024towards}           & TDCR & K & Geo  & search & GS+NLP & IP & \checkmark & -- \\
    \addlinespace
    \multicolumn{9}{@{}l}{\emph{Contact exploited for mechanical support}} \\
    \cite{delson1993bracing}        & Ser  & D   & --   & presc.  & --    & --  & --         & \checkmark \\
    \cite{johnston2020kinematic}    & Ser  & K+S & --   & presc.  & RR    & --  & --         & \checkmark \\
    \cite{wang2021search}           & HR   & K+S & --   & search  & GS    & --  & --         & -- \\
    \cite{natarajan2023torque}      & Ser  & D   & --   & search  & GS+TO & --  & \checkmark & -- \\
    \addlinespace
    \textbf{Ours}                   & \textbf{TDCR} & \textbf{D} & \textbf{CC+F} & \textbf{pairs} & \textbf{TO} & \textbf{GN}
    & \textbf{\checkmark} & \textbf{\checkmark} \\
    \bottomrule
  \end{tabular}}
  {}
  \par\smallskip
  \begin{minipage}{\columnwidth}\footnotesize
  \emph{System}: Hand, Hum (humanoid or animated character), RB (rigid-body system), Soft (FEM soft robot), TDCR (tendon-driven CR), Ser (serial manipulator), HR (hyper-redundant).
  \emph{Model}: D/K/S (dynamics/kinematics/statics).
  \emph{Contact law}: SC (smooth or penalty), CC (complementarity, +F with Coulomb friction), Geo (geometric constraint), -- (none).
  \emph{Selection}: presc.\ (prescribed), patch (predefined patches), det.\ (detected, not planned), search (discrete search over candidates), pairs (all body--obstacle pairs, activation follows from continuous optimization).
  \emph{Problem}: TO (trajectory optimization), QP, GS (graph search), RR (redundancy resolution), NLP.
  \emph{Solver}: QN (quasi-Newton), SQP, SCvx (successive convexification), GN (Gauss--Newton), IP, QP, gen.\ (general NLP solver).
  \end{minipage}
\end{table}
{}
{}
{}
{}
\emph{Penalty-based} contact models compute the force from a penetration depth and an assumed contact stiffness, whereas \emph{complementarity-based} models forbid force and distance from being non-zero simultaneously~\cite{onol2018comparative}. Intermediate formulations anneal a smooth model~\cite{onol2019contact}, relax the complementarity constraint~\cite{manchester2020variational}, or exploit inverse dynamics for model-predictive control~\cite{kurtz2025inverse}.
We adopt the complementarity formulation, which requires no contact stiffness and can be relaxed so that contact forces arise before contact is established (Sec.~\ref{sec.solver}).

\subsubsection{Contact in soft and continuum robots}
{}
{}
{}
{}
{}

{}

\phantomsection\label{pos:5}In soft robotics, FEM-based inverse models enforce Signorini complementarity as a boundary condition while tracking a prescribed end effector trajectory~\cite{coevoet2017optimization} or with actuator commands and contact forces optimized jointly for tip tracking~\cite{zhang2019motion}. Recent work adds Coulomb friction through nonlinear complementarity in differentiable simulation~\cite{menager2025differentiable} and in contact-implicit inverse dynamics~\cite{menager2026frictional}. These methods act instantaneously rather than planning contacts over a horizon.
For CRs, Rao et al.\ plan paths that deliberately exploit contact by a best-first search, with contact as a geometric feasibility constraint of a kinematic model~\cite{rao2024towards}.
Soft growing robots use contact to navigate~\cite{greer2020robust}, plan around obstacle interactions~\cite{selvaggio2020obstacle}, and turn impacts into interaction primitives~\cite{wooten2022environmental}.
In all of these works on soft and continuum robots, contact is avoided, tolerated, or exploited for reachability. The stiffness is never part of the objective.

\subsubsection{Contact exploited for mechanical support}

{}
{}
{}
{}

{}
{}
{}
{}
{}
Delson and West show that bracing never decreases the lowest natural frequency of a manipulator and derive the constraint directions that maximize this effect~\cite{delson1993bracing}. Johnston et al. resolve the redundancy of a braced serial manipulator such that the directional compliance of the end effector is minimized~\cite{johnston2020kinematic}. Both prescribe the bracing location and consider a single configuration.
A snake robot~\cite{wang2021search} and a torque-limited manipulator~\cite{natarajan2023torque} were shown to brace to carry loads, with the bracing locations selected by a discrete search over enumerated candidates and with load support or actuator effort as the objective. The ability of soft robots to stiffen regions of their body was shown in~\cite{bruder2023increasing}.
\phantomsection\label{pos:6}In contrast, in our formulation, all body--obstacle pairs are enumerated as candidates as well, but which of them become active, and when, follows from a continuous optimization over the trajectory whose objective is the stiffness itself.

\subsection{Contribution}

The main contributions of this paper are
\begin{itemize}
    \item a method that lets a pseudo continuum robot (pseudo CR) stiffen itself through environmental contact along a trajectory, without hardware modification,
    \item \phantomsection\label{pos:7}the transfer of contact-implicit TO~\cite{mordatch2012discovery,posa2014direct,onol2019contact} to pseudo CRs, with every body--obstacle pair as a candidate contact whose activation and timing are optimized,
    \item a continuation scheme after~\cite{mordatch2012discovery} that progressively enforces the physical constraints, so that a local solver finds contacts,
    \item \phantomsection\label{pos:8}a stiffness description for pseudo CRs in contact based on loaded equilibrium states, with a tangent-stiffness analysis of the stiffening mechanisms,
    \item and the experimental validation of the stiffening in static poses on hardware.
\end{itemize}

{}
{}
{}
{}
{}

\section{FUNDAMENTALS}
\label{sec.fundamentals}

{}
{}

\subsection{Robot Model}

{}
The pseudo CR is described by a first-order dynamic model under the assumption of slow motion.
As it is composed of several disks rolling on top of each other (Fig.~\ref{fig:setup}a) and is actuated by tendons (Fig.~\ref{fig:setup}b), its mechanical behavior is approximated by a rigid-body model derived in~\cite{job2023multiple}.

The inverse dynamics can be described by
\begin{equation}
\label{eq.dyn_1_order_vec}
\begin{bmatrix}
\vec{\tau}_\ind{j} \\
\vec{\tau}_\ind{t}
\end{bmatrix}
=
\begin{bmatrix}
\begin{array}{@{}l@{}}
\vec{g}(\vec{q}_\ind{j}) + \vec{b}(\vec{q}_\ind{j}) + \vec{d}(\dvec{q}_\ind{j}) + \mathbf{J}_{\tau_\ind{t}}^\ind{T} \vec{\tau}_\ind{t} + \mathbf{J}_{f}^\ind{T} \vec{f}
\end{array} \\
\vec{k}(\vec{q}_\ind{j}, \vec{q}_\ind{t})
\end{bmatrix} \ind{.}
\end{equation}
The vector $\vec{u} = \vec{\tau} = (\vec{\tau}_\ind{j}^\ind{T}, \vec{\tau}_\ind{t}^\ind{T})^\ind{T}$ contains the generalized joint torques and tendon forces, and $\vec{q} = (\vec{q}_\ind{j}^\ind{T}, \vec{q}_\ind{t}^\ind{T})^\ind{T}$ the generalized coordinates. For the robot of Sec.~\ref{sec.experiments}, $\vec{q}_\ind{j}, \vec{\tau}_\ind{j} \in \mathbb{R}^{30}$ and $\vec{q}_\ind{t}, \vec{\tau}_\ind{t} \in \mathbb{R}^{18}$. The model halves the joint resolution: each model joint, with twice the disk thickness, represents two of the ten rolling joints per segment with the same axis, and consecutive model joints alternate their axes.
Furthermore, $\vec{g}$ denotes the gravitational term, \phantomsection\label{pos:9}$\vec{b} = k\,\vec{q}_\ind{j}$ the restoring torque of the backbone with joint stiffness $k$, $\vec{d} = d\,\dvec{q}_\ind{j}$ the viscous damping, and $\vec{k} = k_\ind{t}\bigl(\vec{l}(\vec{q}_\ind{j}) - \vec{l}_0 + \vec{q}_\ind{t}\bigr)$ the forces of elastic tendons with stiffness $k_\ind{t}$, path length $\vec{l}$ and wound-up length $\vec{q}_\ind{t}$, while $\mathbf{J}_{\tau_\ind{t}}(\vec{q})$ and $\mathbf{J}_{f}(\vec{q})$ are the Jacobian matrices of the tendon path lengths and of the contact points, whose transposes project the tendon and contact forces onto the robot joints, both entering on the load side.
Inserting the tendon forces of the second row into the first makes $\vec{h}$ a function of $\vec{q}$, $\dvec{q}$ and $\vec{f}$ only.
The vector $\vec{f}$ stacks the normal forces of \emph{all} potential contacts (Sec.~\ref{sec.contact_env}). Inactive contacts carry zero force.
In the following, the inverse-dynamics mapping \eqref{eq.dyn_1_order_vec} is abbreviated as $\vec{u} = \vec{h}(\vec{q},\dvec{q},\vec{f})$.

\subsection{Contact Model}

\phantomsection\label{pos:10}\emph{Normal} contact is modeled as unilateral contact with the position-level Signorini complementarity conditions~\cite{lelidec2024contact}
\begin{equation}
\label{eq:complementarity}
\vec{\phi}(\vec{q}) \geq 0,\qquad \vec{f} \geq 0 \quad\text{and}\quad \vec{f}^\ind{T}\,\vec{\phi}(\vec{q}) = 0,
\end{equation}
where $\vec{\phi}(\vec{q})$ denotes the distance function and $\vec{f}$ the normal contact forces.
{}
It is the relaxation of this condition in Sec.~\ref{sec.solver}, not the constraint itself, that lets the solver build up contact forces before contact exists and thereby discover contacts at all.

{}
{}
\phantomsection\label{pos:11}Friction at the obstacles is modeled as regularized Coulomb friction: the \emph{tangential} contact force $\vec{f}_{\ind{tan},i}$ opposes the tangential displacement $\Delta\vec{s}_i$ of contact~$i$ relative to the unloaded state,
\begin{equation}
\label{eq:friction}
\vec{f}_{\ind{tan},i} = -\mu\, f_i \tanh\!\Bigl(\frac{\|\Delta\vec{s}_i\|}{\varepsilon}\Bigr) \frac{\Delta\vec{s}_i}{\|\Delta\vec{s}_i\|}\ind{,}
\end{equation}
so that $\|\vec{f}_{\ind{tan},i}\| \leq \mu f_i$, with sliding for $\|\Delta\vec{s}_i\| \gg \varepsilon$ and approximate sticking below. Here, $\mu = 0.5$, $\varepsilon = \SI{1}{\micro\metre}$, and for planar motions $\Delta\vec{s}_i$ reduces to its component along the wall.
The law describes static equilibria: the displacement from the unloaded state takes the place of the sliding velocity.
{}

\subsection{Contact Environment}
\label{sec.contact_env}
{}
{}
{}
\phantomsection\label{pos:12}A potential contact is introduced for every pair of robot body and obstacle.
Here, the obstacles are two planar walls, so the 60 disks give 120 potential contacts, lumped pairwise into 60 candidates at the body centers. The point--wall distance $\phi_i$ is smooth in $\vec{q}$, and the force acts along the wall normal.
For general convex obstacles, switching closest-point features would make $\vec{\phi}$ nondifferentiable, which is not treated here.
\phantomsection\label{pos:13}The disk radius of \SI{7.5}{mm} is accounted for by shifting the walls inward by the radius, so that they act on the disk centers.

\subsection{Stiffness}
\phantomsection\label{pos:14}The stiffness is evaluated at the free tip.
A test load $\vec{f}_\ind{ext}$ at the tip, here along $x$ in the plane of motion (Sec.~\ref{sec.static_pose}), moves it by $\Delta\vec{x}$ from the unloaded to the loaded equilibrium. The secant stiffness is $k = \lVert\vec{f}_\ind{ext}\rVert / \lVert\Delta\vec{x}\rVert$. The compliance is its inverse.
As contacts are unilateral and change under load, $k$ depends on the direction and magnitude of the load. The tangent stiffness follows in Sec.~\ref{sec.cost}.

\section{OPTIMAL CONTROL METHOD}
\label{sec.optimalcontrol}

\subsection{General Problem Formulation}
The system dynamics are discretized using the backward difference $\dvec{q}_\tk = (\vec{q}_\tk-\vec{q}_{\tk-1})/\Delta t$ for $\tk \geq 1$, with $\vec{q}_0$ the initial pose.
The discrete-time optimal control problem over $N$ time steps
\begin{equation}
\label{eq:ocp_discrete_contact}
\begin{aligned}
\min_{\vec{q}_\tk,\,\vec{f}_\tk}
\quad & \sum_{\tk=1}^{N} \vec{l}\!\left(\vec{q}_\tk,\vec{u}_\tk,\vec{f}_\tk\right)
\\[0.5em]
\text{s.t.}\quad
& \vec{u}_\tk = \vec{h}(\vec{q}_\tk,\dvec{q}_\tk,\vec{f}_\tk)
\\
& \vec{f}_\tk \geq 0,\, \vec{\phi}(\vec{q}_\tk) \geq 0, \,\vec{f}^\ind{T}_\tk\,\vec{\phi}(\vec{q}_\tk) = 0
\\
& \vec{q}_0 = \vec{q}_{\mathrm{init}},
\end{aligned}
\end{equation}
is formulated by enforcing the inverse dynamics \eqref{eq.dyn_1_order_vec} as equality constraints and the contact conditions as complementarity constraints \eqref{eq:complementarity} at each time step $\tk$.

\subsection{Cost Terms}
\label{sec.cost}

In $\vec{l}\!\left(\vec{q}_\tk,\vec{u}_\tk,\vec{f}_\tk\right)$ we use three cost terms
\begin{equation}
\label{eq:cost_ls_explicit}
\vec{l}_\tk =
\left\|
\vec{x}(\vec{q}_\tk)-\vec{x}_{\mathrm{ref},\tk}
\right\|_{\mathbf{Q}_{{x}}}^2
+
\left\|
\vec{u}_\tk
\right\|_{\mathbf{Q}_{u}}^2
+
\left\|
\vec{c}_\tk(\vec{q}_\tk)
\right\|_{\mathbf{Q}_{{c}}}^2\,\ind{,}
\end{equation}
which are combined in a weighted sum and formulated as quadratic terms with
$\|\vec{y}\|_{\mathbf{Q}}^2 = \vec{y}^\ind{T} \mathbf{Q}\,\vec{y}$ and weighting matrices $\mathbf{Q}_x$, $\mathbf{Q}_{u}$ and $\mathbf{Q}_{{c}}$\phantomsection\label{pos:15}, which are positive semidefinite and set the trade-off between tracking accuracy, actuation effort and compliance: diagonal entries weight individual components, and off-diagonal entries couple them (Table~\ref{tab:weights}).
The first term denotes the position error between the tip position $\vec{x}(\vec{q}_\tk)$, obtained from the forward kinematics, and its reference $\vec{x}_{\mathrm{ref},\tk}$.
The second term penalizes the control input and thus the actuation effort, and $\vec{c}_\tk(\vec{q}_\tk)$ represents the compliance, which is explained in the following.

Compliance is typically modeled using the local stiffness matrix.
For CRs, such compliance models have been formulated in both task and configuration space~\cite{orekhov2023task}.
{}
{}
\phantomsection\label{pos:16}For the frictionless model with constant tendon forces, the local (tangent) stiffness at an equilibrium is the Hessian of the total potential energy, $\mathbf{K}=\partial\vec{\tau}_\ind{j}/\partial\vec{q}_\ind{j}$ at fixed tendon, contact and tip forces, which comprises the backbone stiffness and the geometric terms of these forces.
With $\mathbf{Z}$ a basis of the joint motions that keep the active contacts closed, and $\mathbf{J}_x$ the tip Jacobian, the Cartesian tangent compliance matrix at the tip~\cite{spong2006robot,gravagne2002manipulability} is
\begin{equation*}
\mathbf{C}_\ind{tan}=\mathbf{J}_x\,\mathbf{Z}\,\bigl(\mathbf{Z}^\ind{T}\mathbf{K}\,\mathbf{Z}\bigr)^{-1}\,\mathbf{Z}^\ind{T}\mathbf{J}_x^\ind{T} .
\end{equation*}
Since contacts are unilateral, the active set depends on the load.
$\mathbf{C}_\ind{tan}$ is therefore direction dependent, changes discontinuously when contacts open or close, and does not capture contacts that close only under load, such as a small gap in a bracing pose.
It therefore serves to explain the resulting stiffening (Sec.~\ref{sec.simulation_results}) rather than as the objective.
{}

{}
{}
{}
{}
\phantomsection\label{pos:17}The optimization therefore uses the finite-load, directional secant compliance between the unloaded and loaded equilibria, whose active contacts may differ.
For each of the $n_\ind{f} \in \{1,2\}$ tip loads $\vec{f}_\ind{ext}^{(i)}$ along $x$ (Table~\ref{tab:weights}), a state $(\vec{q}_\tk^{(i)},\,\vec{f}_\tk^{(i)})$ with contact forces $\vec{f}_\tk^{(i)}$ represents the loaded equilibrium.
The deflection vector for the compliance cost term stacks the $x$-components of the tip displacements,
\begin{equation}
\label{eq:stiffness}
\begin{aligned}
\vec{c}_\tk &= \bigl(\Delta x_\tk^{(1)},\dots,\Delta x_\tk^{(n_\ind{f})}\bigr)^\ind{T},\\
\Delta x_\tk^{(i)} &= \vec{e}_x^\ind{T}\bigl(\vec{x}(\vec{q}_\tk)-\vec{x}(\vec{q}_\tk^{(i)})\bigr).
\end{aligned}
\end{equation}
\phantomsection\label{pos:18}With $\mathbf{Q}_c = \tfrac{1}{2}w_\ind{m}^2\,\mathbf{I} + \tfrac{1}{2}w_\ind{s}^2\,\vec{a}\vec{a}^\ind{T}$ and $\vec{a} = (1,\,-f^{(1)}/f^{(2)})^\ind{T}$, the first part penalizes the displacements and the second the difference $\Delta x^{(1)}/f^{(1)} - \Delta x^{(2)}/f^{(2)}$ of the compliances, which favors equal stiffness in both directions for opposite loads.
As an additional constraint, the condition
\begin{equation}
\label{eq:stiffness_constraints}
\begin{split}
\vec{u}_\tk^{(i)} &= \vec{h}(\vec{q}_\tk^{(i)},\dvec{q}_\tk,\vec{f}_\tk^{(i)}) + \mathbf{J}_{f_\ind{ext}}^\ind{T}(\vec{q}_\tk^{(i)})\, \vec{f}_\ind{ext}^{(i)} \\
&= \vec{u}_\tk = \vec{h}(\vec{q}_\tk,\dvec{q}_\tk,\vec{f}_\tk)
\end{split}
\end{equation}
must hold for each test load, since the generalized joint torques and tendon forces $\vec{u}_\tk$ are required to remain the same for the unloaded and the loaded states, and $\mathbf{J}_{f_\ind{ext}}(\vec{q})$ is the tip Jacobian, whose transpose projects the virtual test load onto the joints with the same sign convention.
{}
{}
\phantomsection\label{pos:19}With equal tendon forces, as under the robot's tendon-force control, tendon elasticity does not contribute to the compliance.
The loaded states share the joint velocity of the unloaded state, i.e., the test loads act during the motion. For a static pose, $\dvec{q}_\tk = \vec{0}$.
Joint and tendon limits were added as further inequality constraints.

\begin{figure}[t]
    \centering
    \def\svgwidth{\columnwidth}
    \graphicspath{{img/}}
    \begingroup
      \setlength{\fboxsep}{0.8pt}%
      \let\svgorigsmash\smash
      \renewcommand{\smash}[1]{\svgorigsmash{\colorbox{white}{\color{black}#1}}}%
      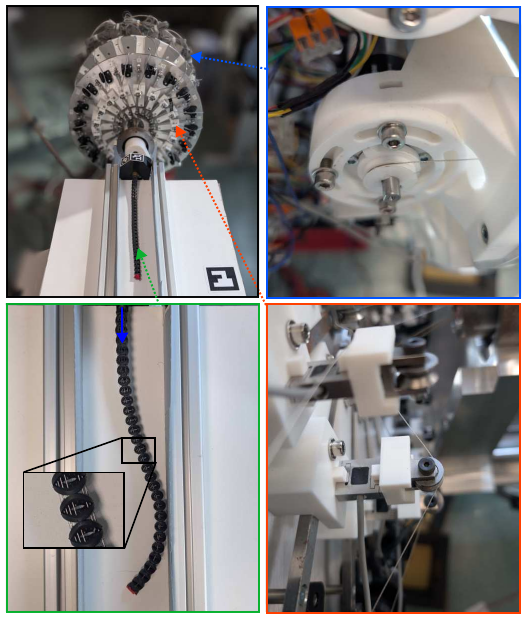
    \endgroup
    \caption{Experimental setup. (a) The pseudo CR, a stack of
    rolling disks on a common backbone, mounted on the actuation unit.
    (b) Close-up of the actuation unit with the tendon-winding mechanism.
    (c) The manipulator in a deformed configuration.
    (d) Load cell with which the tendon force is measured.}
    \label{fig:setup}
\end{figure}

\subsection{Solver with Progressive Constraint Enforcement}
\label{sec.solver}

The optimization problem has many local minima: the stiffness term is nonconvex, and the complementarity condition makes the feasible set disjunctive.

To make the problem tractable, the constrained problem is reformulated as an unconstrained least-squares problem, and a penalty continuation over stages with increasing weights guides the solver. It yields empirically converged solutions (Table~\ref{tab:convergence}) but does not guarantee a feasible or preferred local minimum.
The base and loaded states are stacked into $\vec{q}_{\tk,\ind{full}} = (\vec{q}_{\tk},\,\vec{q}_\tk^{(1)},\dots,\vec{q}_\tk^{(n_\ind{f})})$ and $\vec{f}_{\tk,\ind{full}} = (\vec{f}_{\tk},\,\vec{f}_\tk^{(1)},\dots,\vec{f}_\tk^{(n_\ind{f})})$.
\phantomsection\label{pos:20}Inserting \eqref{eq:cost_ls_explicit}--\eqref{eq:stiffness_constraints} into \eqref{eq:ocp_discrete_contact} yields a sum of squares with one linear term, which is solved with a Gauss--Newton method:
\begin{equation}
\label{eq:lsq_problem}
\begin{aligned}
\min_{\substack{\vec{q}_{\tk,\ind{full}},\\ \vec{f}_{\tk,\ind{full}}}}
\quad & \sum_{\tk=1}^{N} \left\|
\vec{x}(\vec{q}_\tk)-\vec{x}_{\mathrm{ref},\tk}
\right\|_{\mathbf{Q}_{{x}}}^2
+
\left\|
\vec{u}_\tk
\right\|_{\mathbf{Q}_{u}}^2
+
\\
&\textstyle\sum_i\bigl\|\vec{u}_\tk^{(i)} - \vec{u}_\tk\bigr\|_{\mathbf{Q}_{\ind{load}}}^2
+
\left\|
\vec{c}_\tk
\right\|_{\mathbf{Q}_{{c}}}^2
\\
&+
w_\ind{con}\, \vec{f}_{\tk,\ind{full}}^\ind{T}\,\vec{\phi}(\vec{q}_{\tk,\ind{full}})
+
\left\|
\vec{f}_{\tk,\ind{full}}
\right\|_{\mathbf{Q}_{f}}^2
\\
&+
\bigl\|
\widetilde{\min}_\beta\bigl(\vec{g}(\vec{q}_{\tk,\ind{full}},\,\vec{f}_{\tk,\ind{full}})\bigr)
\bigr\|_{\mathbf{Q}_{g}}^2
\end{aligned}
\end{equation}
The vector $\vec{g}(\vec{q}_{\tk,\ind{full}},\,\vec{f}_{\tk,\ind{full}}) \geq \vec{0}$ collects all inequality constraints: the contact distances $\vec{\phi} \geq \vec{0}$, the nonnegativity of contact and tendon forces, the joint limits, and the tip-height bound $x_\ind{z}(\vec{q}_\tk) \geq z_\ind{min}$ on the $z$-component of the forward kinematics $\vec{x}(\vec{q}_\tk)$.
They are softened element-wise by the smooth approximation
\begin{equation}
\label{eq:smoothmin}
\widetilde{\min}_\beta(g_i) = -\tfrac{1}{\beta}\ln\bigl(1+\mathrm{e}^{-\beta g_i}\bigr) \approx \min(0,g_i)\ind{,}
\end{equation}
with transition width $1/\beta$, which becomes a one-sided quadratic penalty in \eqref{eq:lsq_problem}.
The input $\vec{u}_\tk = \vec{h}(\vec{q}_\tk,\dvec{q}_\tk,\vec{f}_\tk)$ is eliminated by substituting the inverse dynamics \eqref{eq.dyn_1_order_vec}.
$\mathbf{Q}_u$ and $\mathbf{Q}_{\ind{load}}$ are block-diagonal and weight the joint and tendon components separately (Table~\ref{tab:weights}):
since the joints are passive, the joint block of $\left\|\vec{u}_\tk\right\|_{\mathbf{Q}_u}^2$ penalizes deviations from $\vec{\tau}_\ind{j} = \vec{0}$ and thus from static equilibrium, while the tendon block regularizes the actual inputs.
The complementarity product enters the objective linearly.
Its nonnegativity is not structural but holds at the returned solutions (Table~\ref{tab:convergence}), so driving it to zero enforces the constraint.
{}
An additional regularization term $\left\|\vec{f}_{\tk,\ind{full}}\right\|_{\mathbf{Q}_{f}}^2$ improves the conditioning and, in the unloaded state, suppresses preloading unless it is switched off (Table~\ref{tab:weights}).

The optimization is carried out in multiple stages. In the first, a very small weight on the dynamic constraint lets the solver select contact forces and joint configurations freely, without requiring static equilibrium.
In the second, it is raised to enforce static equilibrium, following the continuation principle of~\cite{mordatch2012discovery}. The complementarity weight is $w_\ind{con} = 50$ for the static poses and rises from 100 to 500 for the trajectory. For the static poses, friction~\eqref{eq:friction} is added in a third stage.
\phantomsection\label{pos:21}Steps are damped in Levenberg--Marquardt fashion (initial damping $10^{-3}$, halved after accepted and doubled after rejected steps, accepted if the cost decreases), and a stage ends at $\|\nabla J\|_\infty < 10^{-6}$ for the objective $J$ of~\eqref{eq:lsq_problem} or after 500 iterations.
With dense linear algebra, a static pose has 327 variables and takes 13--18\,s per stage, and a trajectory of 30 steps has 9810 variables and takes \SI{68}{min}.
{}
\phantomsection\label{pos:22}All stages end at the iteration limit, with the relaxed constraints satisfied tightly in all states (Table~\ref{tab:convergence}).
\phantomsection\label{pos:23}The stiffness of the static poses, however, is recomputed at constant tendon forces with strictly enforced complementarity, $0 \leq f_i \perp \phi_i \geq 0$ for all $i$, by load continuation from the tangentially relaxed unloaded state, without and with friction~\eqref{eq:friction}. A residual tangential force of up to $\mu f$ from approaching the preloaded pose changes it by at most \SI{6}{\percent} for loads $\geq \SI{0.1}{N}$, and $\mathbf{Z}^\ind{T}\mathbf{K}\mathbf{Z}$ remains positive definite, so the loaded equilibria are stable and reachable.

{}

\begin{table}[tb]
  \centering
  \caption{Weighting matrices of the cost terms in \eqref{eq:lsq_problem} and smoothing
  parameters $\beta$ for the static-pose optimizations of the three contact scenarios in Fig.~\ref{fig:measurement}~(b)--(d), with $\mathbf{Q} = \tfrac{1}{2}\,\mathrm{diag}(\vec{w})^2$ for residuals weighted by $\vec{w}$.
  \emph{Base} denotes the unloaded state $\vec{q}_\tk$, \emph{load} the
  loaded states $\vec{q}_\tk^{(i)}$.
  The two values of $\mathbf{Q}_{u,\ind{j}}$ refer to the first and the second optimization stage.}
  \label{tab:weights}
  \phantomsection\label{pos:24}%
  \footnotesize
  \setlength{\tabcolsep}{2pt}
  {}
  \begin{tabular}{@{}llccc@{}}
    \toprule
    Term & Symbol & Bracing & Preload. & S-shape \\
    \midrule
    Test load 1 (N) & $f_1$ & $0.1$ & $0.1$ & $0.01$ \\
    Test load 2 (N) & $f_2$ & -- & $-0.1$ & $-0.01$ \\
    Position error & $\mathbf{Q}_x$ & \multicolumn{3}{c}{$\mathrm{diag}(8\cdot 10^{4},\, 8\cdot 10^{4},\, 0)$} \\
    Input reg.\ joints & $\mathbf{Q}_{u, \ind{j}}$ & \multicolumn{3}{c}{$5\cdot 10^{-7}\,\mathbf{I}$ and $5\cdot 10^{3}\,\mathbf{I}$} \\
    Input reg.\ tendons & $\mathbf{Q}_{u, \ind{t}}$ & \multicolumn{3}{c}{$4.5\cdot 10^{-6}\,\mathbf{I}$} \\
    Joint consistency & $\mathbf{Q}_{\ind{load}, \ind{j}}$ & \multicolumn{3}{c}{$5\cdot 10^{9}\,\mathbf{I}$} \\
    Tendon consistency & $\mathbf{Q}_{\ind{load}, \ind{t}}$ & \multicolumn{3}{c}{$5\cdot 10^{7}\,\mathbf{I}$} \\
    Complementarity & $w_\ind{con}$ & \multicolumn{3}{c}{$50$} \\
    $\vec{\phi} \geq \vec{0}$, $\vec{f} \geq \vec{0}$ & $\mathbf{Q}_g$ & \multicolumn{3}{c}{$5\cdot 10^{11}\,\mathbf{I}$} \\
    Contact-force reg.\ (base) & $\mathbf{Q}_f$ & $5\cdot 10^{5}\,\mathbf{I}$ & $\mathbf{0}$ & $5\cdot 10^{5}\,\mathbf{I}$ \\
    Contact-force reg.\ (load) & $\mathbf{Q}_f$ & \multicolumn{3}{c}{$0.5\,\mathbf{I}$} \\
    Compliance ($\times 10^{4}$) & $\mathbf{Q}_c$ & $0.25$ & $\bigl[\begin{smallmatrix} 2.125 & 2 \\ 2 & 2.125 \end{smallmatrix}\bigr]$ & $\bigl[\begin{smallmatrix} 2.125 & 2 \\ 2 & 2.125 \end{smallmatrix}\bigr]$ \\
    Joint limits & $\mathbf{Q}_g$ & \multicolumn{3}{c}{$5\cdot 10^{3}\,\mathbf{I}$} \\
    Tendon forces $\geq 0$ & $\mathbf{Q}_g$ & \multicolumn{3}{c}{$0.5\,\mathbf{I}$} \\
    Tip-height bound & $\mathbf{Q}_g$ & -- & -- & $5\cdot 10^{3}$ \\
    Friction (stage 3) & $\mu$, $\varepsilon$ & \multicolumn{3}{c}{$0.5$, \SI{1}{\micro\metre}} \\
    \midrule
    Smoothing dist., forces & $\beta$ & \multicolumn{3}{c}{$10^{4}$} \\
    Smoothing limits & $\beta$ & \multicolumn{3}{c}{$10^{6}$} \\
    \bottomrule
  \end{tabular}
  {}
\end{table}

\begin{table}[tb]
  \centering
  \caption{Convergence and constraint satisfaction of the static-pose optimizations: maximum residuals and extreme values over the unloaded and loaded states.}
  \label{tab:convergence}
  \phantomsection\label{pos:25}%
  \footnotesize
  \setlength{\tabcolsep}{2pt}
  {}
  \begin{tabular}{@{}llccc@{}}
    \toprule
    Quantity & Symbol & Bracing & Preload. & S-shape \\
    \midrule
    Iterations (stage 1/2/3) & & \multicolumn{3}{c}{500/500/500} \\
    Time (stage 1/2/3) & s & 14/13/17 & 14/12/18 & 13/12/17 \\
    Gradient norm & $\|\nabla J\|_\infty$ & 0.021 & 0.16 & 73 \\
    Joint torque (mN\,m) & $\max|\tau_\ind{j}|$ & 0.17 & 0.17 & 0.98 \\
    Tendon-force diff.\ (N) & & \multicolumn{3}{c}{$< \num{2e-10}$} \\
    Contact distance (mm) & $\min_i \phi_i$ & 0.80 & 0.81 & 0.81 \\
    Contact force (mN) & $\min_i f_i$ & 0.60 & 0.84 & 0.60 \\
    Complementarity (mN\,m) & $\max_i |f_i\phi_i|$ & 0.13 & 0.21 & 0.084 \\
    \bottomrule
  \end{tabular}
  {}
\end{table}

The robot model, the contact model, and the constrained cost function were implemented symbolically in MATLAB using CasADi~\cite{Andersson2019}.
{}

\section{SIMULATION RESULTS}
\label{sec.simulation_results}

Two scenarios were investigated in simulation: stiffness optimization for a single \emph{static pose} (Sec.~\ref{sec.static_pose}), and stiffness optimization over an entire \emph{trajectory} (Sec.~\ref{sec.trajectory}).

\subsection{Static Pose}
\label{sec.static_pose}

{}
The robot's motion is constrained to a horizontal plane, in which gravity does not act.
\phantomsection\label{pos:26}The coordinate frame is attached to the robot base, with $z$ along the undeformed backbone and $x$ in the plane of motion. The tip height is therefore measured along the robot axis and not against gravity.

{}
\phantomsection\label{pos:27}Bracing and preloading start from random contact forces and coordinates in $[-10^{-6},\,10^{-6}]$, and the S-shape from an S-shaped bias of \SI{3e-3}{rad}. Over five random initializations, all scenarios converged to the same pose or its mirror image.
The tip is constrained laterally to the start axis, and, for the S-shape, a lower bound on the tip height prevents the trivial escape of shortening the robot.
Two planar obstacles are positioned on either side of the robot.
\phantomsection\label{pos:28}The task is to hold the free tip, which never touches the obstacles, at its commanded position against an external tip force representing the tool's process force, while contact is established only along the robot body.

\begin{figure*}[t]
  \centering
  \input{img/stiffness_load_axes}%
  \newcommand{\slbox}[1]{{\setlength{\fboxsep}{0.5pt}\colorbox{white}{\rule[-2.5pt]{0pt}{9.5pt}\makebox[34pt]{\fontencoding{OT1}\fontfamily{cmr}\selectfont #1}}}}%
  \newcommand{\slxlab}{\makebox[0pt]{\raisebox{1.6pt}{\slbox{$x$ in m}}}}%
  \newcommand{\slzlab}{\makebox[0pt]{\raisebox{87pt}{\rotatebox{90}{{\setlength{\fboxsep}{0.5pt}\colorbox{white}{\rule[-3.5pt]{0pt}{11pt}\makebox[44pt]{\fontencoding{OT1}\fontfamily{cmr}\selectfont $z$ in m}}}}}}}%
  \newcommand{\slsimlab}{\raisebox{0.352\textwidth}{{\setlength{\fboxsep}{1pt}\colorbox{white}{\textcolor[rgb]{0,0.447,0.741}{simulated}}}}}%
  \footnotesize
  \makebox[\textwidth][l]{%
    \hspace*{\slLA\textwidth}\makebox[\slW\textwidth]{(a) Straight}%
    \hspace*{\slLB\textwidth}\makebox[\slW\textwidth]{(b) Bracing}%
    \hspace*{\slLC\textwidth}\makebox[\slW\textwidth]{(c) Preloading}%
    \hspace*{\slLD\textwidth}\makebox[\slW\textwidth]{(d) S-Shape}}\\[1pt]
  \makebox[\textwidth][l]{%
    \hspace*{\slPA\textwidth}\raisebox{\slDA\textwidth}{\includegraphics[width=\slWpA\textwidth]{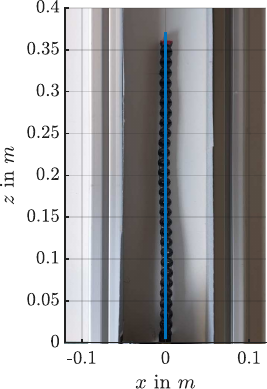}\llap{\makebox[\slWpA\textwidth][l]{\hspace*{\slLA\textwidth - \slPA\textwidth + \slW\textwidth/2}\slxlab\hspace*{-\slLA\textwidth + \slPA\textwidth - \slW\textwidth/2}\hspace*{5.2pt}\slzlab\hspace*{\slLA\textwidth - \slPA\textwidth - 2.2pt}\slsimlab\hfill}}}%
    \hspace*{\slPB\textwidth}\raisebox{\slDB\textwidth}{\includegraphics[width=\slWpB\textwidth,trim={\slTB{} 0 0 0},clip]{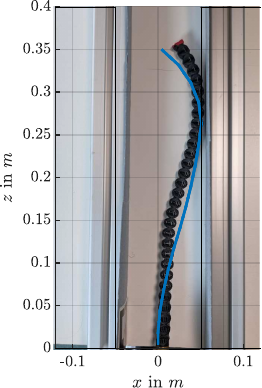}\llap{\makebox[\slWpB\textwidth][l]{\hspace*{\slW\textwidth/2}\slxlab\hfill}}}%
    \hspace*{\slPC\textwidth}\raisebox{\slDC\textwidth}{\includegraphics[width=\slWpC\textwidth,trim={\slTC{} 0 0 0},clip]{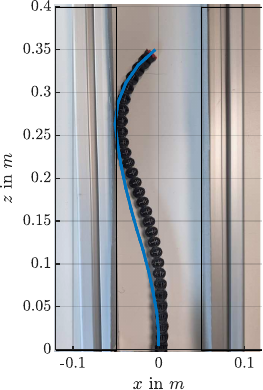}\llap{\makebox[\slWpC\textwidth][l]{\hspace*{\slW\textwidth/2}\slxlab\hfill}}}%
    \hspace*{\slPD\textwidth}\raisebox{\slDD\textwidth}{\includegraphics[width=\slWpD\textwidth,trim={\slTD{} 0 0 0},clip]{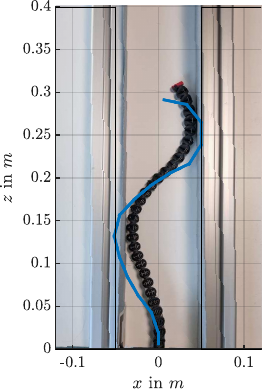}\llap{\makebox[\slWpD\textwidth][l]{\hspace*{\slW\textwidth/2}\slxlab\hfill}}}}\\
  \phantomsection\label{pos:29}%
  \includegraphics[width=\textwidth]{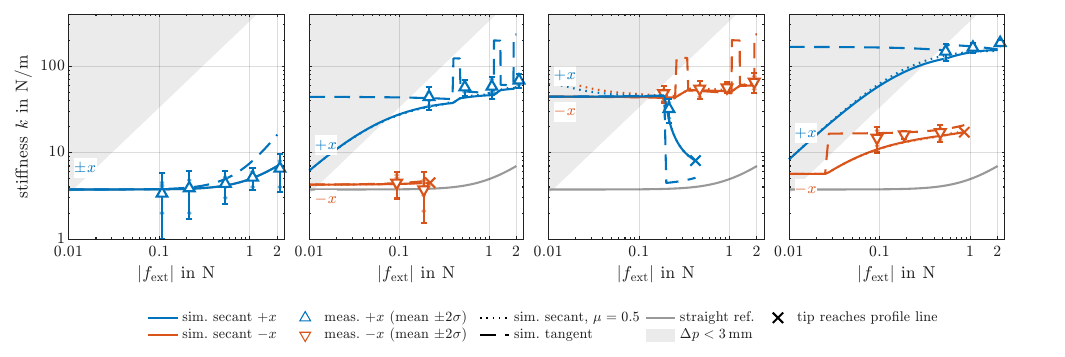}
  \caption{Optimized shapes and their experimental validation, with the simulated shape superimposed in blue on a photograph of the robot. The configurations are: (a) nominal state, (b) bracing with one contact ($f = $ \SI{0}{N}), (c) preloading with one contact ($f = $ \SI{0.33}{N}), and (d) an S-shape formed by two contacts ($f = $ \SI{0}{N}). Bottom: tip stiffness over the load. Lines: simulation with constant tendon forces and strictly enforced contact conditions, with friction~\eqref{eq:friction} for the dotted lines. Gray: straight pose. Markers: mean of five measurements with $\pm2$ standard deviations, dots: individual repetitions. Load steps with a displacement below \SI{3}{mm} (gray area) are not resolvable and are omitted.}
  \label{fig:measurement}
\end{figure*}

Fig.~\ref{fig:measurement} depicts four poses. (a) shows the straight reference.
As expected, the stiffness is very low (about \SI{4}{N/m} up to \SI{0.5}{N}, Fig.~\ref{fig:measurement}a) owing to the high length-to-diameter ratio.

Fig.~\ref{fig:measurement}~(b) and~(c) show poses optimized for an external force applied at the robot tip in the positive $x$-direction.
\phantomsection\label{pos:30}The contact-force regularization $\mathbf{Q}_f$ of the unloaded state (Table~\ref{tab:weights}) determines which of the two solutions results.
Solution (b), which we term \emph{bracing}, is characterized by contact that is only just established, with a contact force close to zero.
Solution (c), which we term \emph{preloading}, builds up a contact force that counteracts the external load and keeps the contact closed under it. Contact is lost once the external force exceeds the preload.

Fig.~\ref{fig:measurement} (d), in contrast, shows the pose optimized for external forces acting at the robot tip in both the negative and positive $x$-directions.
Preloading would stiffen both directions as well, but at higher tendon forces. With the contact-force regularization active, the robot establishes contact in both directions and adopts an \emph{S-shape}.
In simulation, the S-shape stiffens both directions, though more strongly in the positive direction (\SI{121}{N/m} versus \SI{16}{N/m} at \SI{0.5}{N}, compared with \SI{4.1}{N/m} for the straight pose, Fig.~\ref{fig:measurement}).

{}
\phantomsection\label{pos:31}The tangent analysis of Sec.~\ref{sec.optimalcontrol} explains these mechanisms.
The geometric terms in $\mathbf{K}$ change the tip stiffness by less than \SI{7}{\percent} up to a load of \SI{2}{N}, so the stiffening stems almost entirely from the contact constraint $\mathbf{Z}$.
For a straight robot, a contact at the relative height $\xi$ raises the tip stiffness by the factor $4/\bigl(4-\xi(3-\xi)^2\bigr)$, e.g., 14 for $\xi=0.7$.
In the bracing pose, the contact is established only for loads towards the obstacle and raises the tangent stiffness from \SI{4.3}{N/m} to \SI{44}{N/m}.
In the preloaded pose, the contact force of \SI{0.33}{N}, which changes by 1.7 times the tip load, keeps the contact active up to \SI{0.19}{N} in the opening direction, beyond which the measured stiffness drops (Fig.~\ref{fig:measurement}c).
The S-shape provides one obstacle for each direction, and its stiffness grows with the load as the contact migrates towards the tip.
\phantomsection\label{pos:32}Over all in-plane load directions at \SI{0.1}{N}, bracing and the S-shape reach at least \SI{26}{N/m} and \SI{56}{N/m} towards their obstacle but only \SI{4.3}{N/m} and \SI{11}{N/m} away from it (straight robot: \SI{3.8}{N/m}), whereas preloading reaches at least \SI{40}{N/m} in all directions.
{}

\subsection{Trajectory}
\label{sec.trajectory}

\begin{figure}[t]
    \centering
    \def\svgwidth{0.92\columnwidth}
    \graphicspath{{img/}}
    \begingroup%
  \makeatletter%
  \providecommand\color[2][]{%
    \errmessage{(Inkscape) Color is used for the text in Inkscape, but the package 'color.sty' is not loaded}%
    \renewcommand\color[2][]{}%
  }%
  \providecommand\transparent[1]{%
    \errmessage{(Inkscape) Transparency is used (non-zero) for the text in Inkscape, but the package 'transparent.sty' is not loaded}%
    \renewcommand\transparent[1]{}%
  }%
  \providecommand\rotatebox[2]{#2}%
  \newcommand*\fsize{\dimexpr\f@size pt\relax}%
  \newcommand*\lineheight[1]{\fontsize{\fsize}{#1\fsize}\selectfont}%
  \ifx\svgwidth\undefined%
    \setlength{\unitlength}{252.00000433bp}%
    \ifx\svgscale\undefined%
      \relax%
    \else%
      \setlength{\unitlength}{\unitlength * \real{\svgscale}}%
    \fi%
  \else%
    \setlength{\unitlength}{\svgwidth}%
  \fi%
  \global\let\svgwidth\undefined%
  \global\let\svgscale\undefined%
  \makeatother%
  \begin{picture}(1,0.56242969)%
    \lineheight{1}%
    \setlength\tabcolsep{0pt}%
    \put(0,0){\includegraphics[width=\unitlength,page=1]{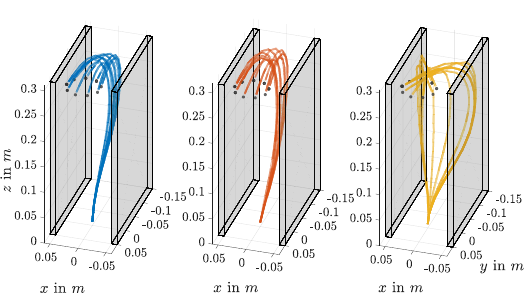}}%
    \put(0.03764933,0.51300688){\color[rgb]{0.12941176,0.12941176,0.12941176}\makebox(0,0)[t]{\lineheight{1.25}\smash{\begin{tabular}[t]{c}a)\end{tabular}}}}%
    \put(0.37374267,0.51300689){\color[rgb]{0.12941176,0.12941176,0.12941176}\makebox(0,0)[t]{\lineheight{1.25}\smash{\begin{tabular}[t]{c}b)\end{tabular}}}}%
    \put(0.68650711,0.51300688){\color[rgb]{0.12941176,0.12941176,0.12941176}\makebox(0,0)[t]{\lineheight{1.25}\smash{\begin{tabular}[t]{c}c)\end{tabular}}}}%
  \end{picture}%
\endgroup%

    \caption{Tracked circular trajectories for the three optimization strategies:
    (a) position-only tracking, (b) free-space stiffening without
    environmental contact, and (c) contact-aware stiffening. In (c), the
    contacts are not prescribed.}
    \label{fig:simulation_traj}
\end{figure}

To validate the method in simulation along a continuous path, a circular trajectory was prescribed for the robot tip, with no constraints placed on the orientation. It is discretized into $N = 30$ time steps of $\Delta t = \SI{0.05}{s}$.
The framework was evaluated under three optimization scenarios (Fig.~\ref{fig:simulation_traj}). The baseline (a), which we term \emph{position-only tracking}, considered only the position tracking error, leaving $\mathbf{Q}_{{c}} = \mathbf{0}$. In \emph{free-space stiffening} (b), stiffness was optimized, but environmental contacts were excluded. The position objective was weighted significantly higher than the stiffness objective, forcing the solver to use the robot's null space for stiffening. Finally, \emph{contact-aware stiffening} (c) fully leveraged the framework by optimizing stiffness while actively exploiting environmental contacts.

\begin{figure}[!tb]
    \centering
    \includegraphics[width=\columnwidth]{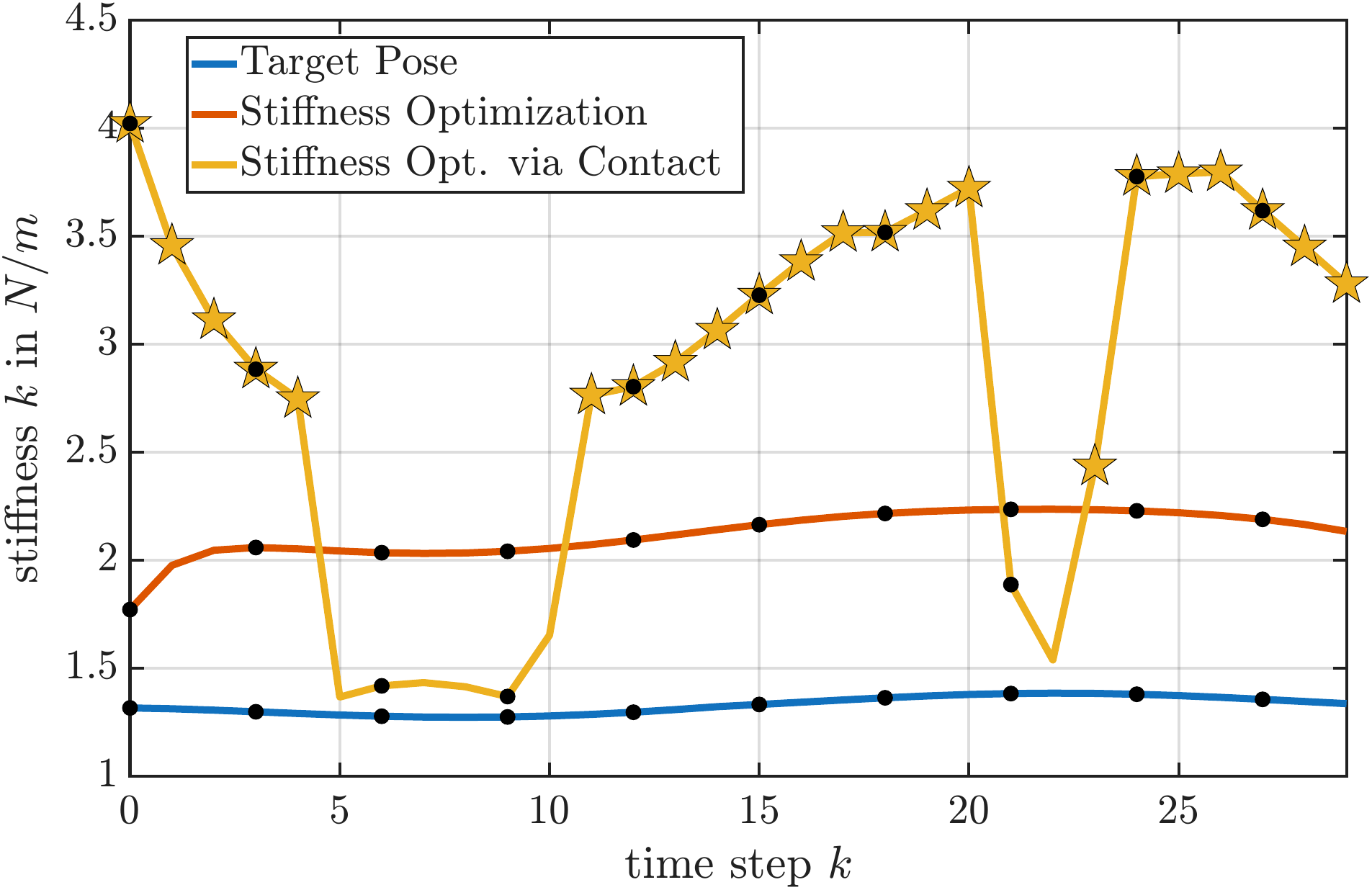}\llap{\makebox[\columnwidth][l]{\hspace*{4.0pt}\makebox[0pt]{\raisebox{49.5pt}{\rotatebox{90}{{\setlength{\fboxsep}{0.3pt}\colorbox{white}{\rule[-2.2pt]{0pt}{7.4pt}\makebox[77pt]{\fontsize{6.6}{7}\fontencoding{OT1}\fontfamily{cmr}\selectfont stiffness $k$ in N/m}}}}}}\hfill}}
    \caption{Comparison of the stiffness for the three optimization strategies. The dots mark the selected time steps in Fig.~\ref{fig:simulation_traj}. The stars mark the time steps in which the robot is in contact with the environment.}
    \label{fig:traj_stiff}
\end{figure}

Fig.~\ref{fig:traj_stiff} shows the stiffness for each time step. \phantomsection\label{pos:33}At every node, two test loads of $\pm\SI{0.025}{N}$ act along $x$, and $k$ is the mean of the two directional secant stiffnesses, read from the optimized states.
Averaged over the trajectory, the stiffness obtained with contact exceeds that obtained without contact by \SI{34}{\%}.
The two pronounced drops in Fig.~\ref{fig:traj_stiff} mark the instants at which the robot changes the side of the environment it braces against, which is not prescribed.
\phantomsection\label{pos:34}The mean (maximum) tracking errors are 0.04 (0.30), 0.05 (0.29) and 0.05 (0.31)\,mm for (a)--(c), the tendon forces reach up to 177, 238 and \SI{233}{N}, and the residual joint torques stay below \SI{1.6}{mN.m}.

\section{EXPERIMENTAL RESULTS}
\label{sec.experiments}

\subsection{Robot Setup}
\label{sec.robot_setup}

The robot setup is based on a 3D-printed pseudo CR comprising six serial segments~\cite{kim2014stiffness}.
Each segment consists of ten disks that roll against one another, with a double Nitinol backbone between each adjacent pair.
Actuation of each segment is achieved by three tendons evenly spaced around the robot’s longitudinal axis.
This design provides two degrees of freedom (DoF) per segment (Fig.~\ref{fig:setup}c).

Each tendon is driven by its own brushless DC motor and passes over a load cell (Fig.~\ref{fig:setup}d).
A real-time computer closes a PI tendon-force loop with motor velocity as the manipulated variable.

All geometric model parameters were adopted from the CAD models. Only the stiffness of the Nitinol backbone was identified experimentally\phantomsection\label{pos:35}, from the straight configuration (Fig.~\ref{fig:measurement}a). An assumed tendon stiffness $k_\ind{t} = \SI{10}{N/mm}$ does not affect the results at constant tendon forces, and neither the link masses nor the damping coefficients had to be identified.
In the static experiments, the damping term vanishes, and the simulated trajectories use the unidentified model value $d = \SI{5}{N.m.s/rad}$.
The robot rests on a flat support, whose sliding friction in the plane of motion is not modeled. \phantomsection\label{pos:36}Its capacity of about \SI{0.15}{N} (\SI{50}{g}, $\mu \approx 0.3$) is partly absorbed into $k$, which is identified on the same support.
\phantomsection\label{pos:37}The obstacles are two aluminum profiles at \SI{50}{mm} on either side of the robot axis (Fig.~\ref{fig:measurement}).

\subsection{Measurement of Stiffness}
\label{sec.measurement_of_stiffness}

{}
{} \phantomsection\label{pos:38}Each configuration was measured five times.
The optimized simulated tendon tensions are used as reference setpoints for the robot's inputs. The experiments are constrained to planar 2D motions, since uncompensated gravity and high internal friction affect the accuracy of the 3D model.
Stiffness is measured by applying defined external forces to the robot tip via cables, pulleys, and weights.
{}
{}
In each repetition, the applied weight was increased stepwise to \SI{0.1}{N}, \SI{0.2}{N}, \SI{0.5}{N}, \SI{1}{N}, and \SI{2}{N}, and the secant stiffness was evaluated at every step with respect to the unloaded state.
The deflection is determined from images of the unloaded and deformed states, recorded with an Intel RealSense D435 at $1280 \times 720$ pixels from a distance of about \SI{0.5}{m} and undistorted with a pinhole model. With ArUco markers for scale, the tip position is manually extracted, and the directional stiffness follows from the known loads and measured displacements. \phantomsection\label{pos:39}With about \SI{0.5}{mm} per pixel and a manual extraction uncertainty of two pixels, the displacement error is about \SI{1}{mm}. A load step is therefore discarded if the tip displacement of any repetition is below \SI{3}{mm}.

Fig.~\ref{fig:measurement} shows the real robot alongside the simulated static poses. Below the photographs, the measured stiffness is plotted against the load together with the simulation, which holds the optimized tendon forces constant, as the tendon-force control does on the robot, and enforces the contact conditions strictly (Sec.~\ref{sec.optimalcontrol}).
\phantomsection\label{pos:40}Simulation and measurement agree within two standard deviations at 19 of the 22 load steps, including all steps of the straight and the preloaded configuration.
The exceptions are one step of the bracing pose and two of the S-shape, where the simulation is 15--25\,\% more compliant.
At equal load, contact raises the stiffness over the straight pose by a factor of about 11 for bracing in $+x$, 8 and 12 for preloading in $+x$ and $-x$, and up to 34 for the S-shape in $+x$, while bracing leaves the $-x$ direction unchanged.
Friction at the obstacles~\eqref{eq:friction} moves the optimized poses by at most \SI{0.3}{mm} and changes the simulated stiffness in the measured load range by at most \SI{9}{\percent} (Fig.~\ref{fig:measurement}), less than the scatter between repetitions.

{}
{}
{}
{}

\section{DISCUSSION}
\label{sec.discussion}

The experiments show that the stiffening predicted by the optimization also occurs on the real robot\phantomsection\label{pos:41}: with the backbone stiffness identified from the straight configuration alone, the model reproduces the measured stiffness of the stiffened configurations within \SI{25}{\percent} of the measured values, as well as its increase with the load.
Three observations qualify this agreement.
First, at the 3 of 22 load steps beyond the scatter, the model is too compliant. Friction at the obstacles explains at most \SI{9}{\percent}, and the remainder lies within the scatter of up to \SI{20}{\percent}, which points to static friction in the tendon path, friction on the support and hysteresis, none of which the setup separates.
Second, the stiffness depends sensitively on the contact location, as the free length above the contact enters cubically, while the relaxed optimization places a contact only to within a few disks. The model thus reliably predicts which contacts form and which directions they stiffen, but a pose's stiffness only within about \SI{25}{\percent}.
Third, only static poses were validated on hardware, and the trajectories are simulation results.
\phantomsection\label{pos:42}The measured secant stiffness, the load over the resulting tip displacement, includes contacts that close or open on the way, whereas the tangent stiffness is the local slope at one equilibrium under the active contacts and jumps where a contact closes.
{}

{}
{}
The solver is local: the continuation guides it past local minima, and the solutions were reproducible up to mirror symmetry over random initializations (Sec.~\ref{sec.static_pose}), but the stiffest attainable solution is not certified.

The weights are tuned per scenario, which still limits the autonomy, although the contacts are never prescribed.

\section{CONCLUSIONS}
\label{sec.conclusion}
\addtolength{\textheight}{12pt} %

This work has shown that a pseudo CR can increase its own stiffness by actively exploiting environmental contact: in an individual pose on hardware, and along a complete trajectory in simulation.
The number, location, and timing of the contacts follow from the optimization.

In the experiments, the measured stiffness increases by up to a factor of 34 in the primary direction of support, on an unmodified robot, and only the preloaded pose achieves a comparable increase in both directions.
{}
{}

Future work should account for friction along trajectories and in the tendon path and determine the weight schedule automatically. \phantomsection\label{pos:43}Trajectories and a task with a tool at the tip, whose stiffness bounds the process force, remain to be validated on hardware. {}

\section*{ACKNOWLEDGMENT}

This work was supported by the Lower Saxony Ministry for Science and Culture (program ``zukunft.niedersachsen'', project ``REST'').

\bibliography{masterbib}
\bibliographystyle{IEEEtran}

\end{document}